\documentclass[10pt,twocolumn,letterpaper]{article}

\usepackage[pagenumbers]{cvpr}
\usepackage{booktabs}
\usepackage{pifont}
\usepackage{graphicx}
\usepackage{subcaption}
\usepackage{multirow}
\usepackage{makecell, multicol, diagbox}
\usepackage{xcolor, colortbl}
\usepackage{array}
\usepackage[accsupp]{axessibility}
\newcolumntype{C}[1]{>{\centering\arraybackslash}p{#1}}

\definecolor{tableOrange}{HTML}{FF822F}
\colorlet{tableAccent}{tableOrange!50!black}
\colorlet{tableHighlight}{tableOrange!10}
\definecolor{tableMuted}{gray}{0.42}
\definecolor{tableRule}{gray}{0.60}
\newcommand{\tablemidrule}{\arrayrulecolor{tableRule}\midrule\arrayrulecolor{black}}
\newcommand{\tableref}[1]{\textcolor{tableMuted}{\textit{#1}}}
\newcommand{\tableours}[1]{%
  \begingroup
  \setbox0=\hbox{#1}%
  \makebox[\wd0][l]{\color{tableAccent}\bfseries #1}%
  \endgroup
}

\definecolor{cvprblue}{rgb}{0.21,0.49,0.74}
\usepackage[pagebackref,breaklinks,colorlinks,allcolors=cvprblue]{hyperref}

\title{QAPT: Question-Aware Path Tracing for Vision-Language Models}

\author{
    Jiahui Fan$^{1}$ 
    \quad 
    Matthias Nie{\ss}ner$^{1}$
    \\
    $^{1}$Technical University of Munich, Germany 
}

\begin{document}

\twocolumn[{%
\renewcommand\twocolumn[1][]{#1}%
\maketitle
\begin{center}
\includegraphics[width=\linewidth]{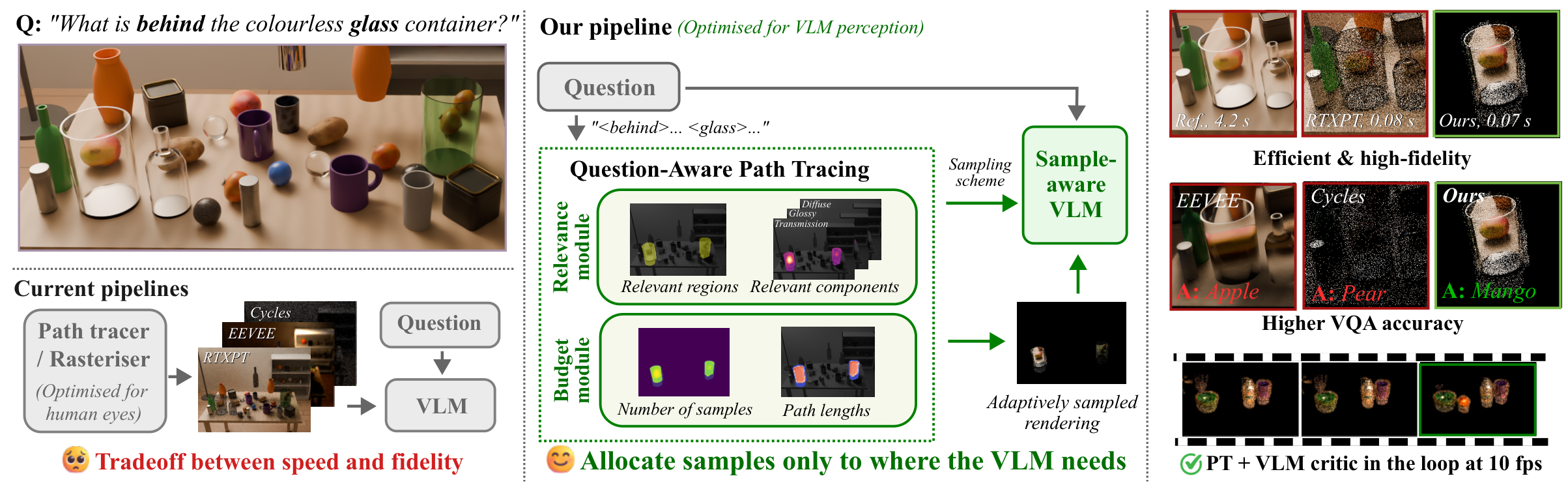}
\captionof{figure}{
We propose QAPT, a novel path tracing (PT) pipeline that reads the questions first, then allocates samples to optimise for the downstream vision-language model (VLM)'s accuracy, instead of the satisfaction of human eyes.
QAPT focuses on the evidence, leading to higher VQA accuracy and less end-to-end time cost, enabling PT in VLM-in-the-loop applications at an interactive frame rate.
Project page: \textit{\url{https://whois-jiahui.fun/project_pages/QAPT}}.
}
\label{fig:teaser}
\end{center}

}]

\begin{abstract}
Vision-language models (VLMs) are widely applied and evaluated on rendered images inside embodied-AI or agentic loops, where they serve as a reward or critic model. Recently, physically based path tracing (PT) is increasingly adopted in such pipelines for higher-fidelity rendering, but at considerable sampling cost, especially for difficult light transports.
We observe that a visually satisfying full rendering is not always necessary for a VLM to answer the question, and not all pixels and samples contribute equally to the answer accuracy.
We propose QAPT, a question-aware PT pipeline that allocates samples with emphasis on the regions and path components that are most relevant to the question.
We first introduce a relevance module that predicts the significance of each pixel and path component to the question, and a budget module that predicts the sampling budget. We allocate the samples according to the question relevance. After that, our renderings allow for a fine-tuned sample-aware VLM that ignores regions without useful samples to answer the question more efficiently and accurately.
In evaluations on our controlled synthetic VQA dataset, QAPT achieves higher VLM accuracy than rendering and VLM acceleration baselines, using only 0.8 samples per pixel per frame on average.
QAPT enables PT with VLM in the loop at an interactive frame rate ($\sim$10 frames per second) on an NVIDIA RTX 4090 GPU, with $\sim$+20/54 p.p. success rates and $\sim$1.6--2.8$\times$ end-to-end speedup, compared to other rendering baselines in two agentic scenarios.
\end{abstract}

\section{Introduction}
\label{sec:intro}

Vision-language models (VLMs) are widely applied and evaluated on rendered images inside embodied-AI or agentic pipelines, serving as a reward or critic model~\cite{rocamonde2024vision,wang2024rl,wu2024gpt,hu2024scenecraft}. When faithful appearance and accurate light transport are crucial for answering questions, the techniques of ray tracing and path tracing (PT) are increasingly adopted in recent research~\cite{gu2025blendergym,huang2024blenderalchemy,li2026simplevla,li2024evaluating,chen2025robotwin}. Although providing the most faithful renderings, PT requires a large number of samples per pixel (spp) to converge, especially for complex light transports; denoisers~\cite{chaitanya2017interactive,bako2017kernel,afra2024intel} can help, but still require a basic number of samples to keep significant cues like highlights.

To improve the sampling efficiency, a common way is to spend the samples adaptively, which can happen in both the path and screen space.
A rich line of work~\cite{veach1997robust,vorba2014line,muller2017practical,rath2020variance,rath2022ears,bitterli2020spatiotemporal,ouyang2021restir} focuses on efficient sampling of complex light paths; however, it aims only for better human perception and full-image faithfulness, instead of being tailored for downstream consumers like VLMs.
Techniques such as foveated and multi-resolution rendering~\cite{guenter2012foveated,patney2016towards,stengel2016adaptive,meng2018kernel,kaplanyan2019deepfovea,weier2017perception} typically keep full quality only around foveas or regions of interest (RoI), which are specified by eye trackers for a human viewer. Recently, researchers have also introduced this idea into vision models~\cite{jonnalagadda2021foveater,min2022peripheral,chen2025eye,ebouky2026gazevlm,min2026foveated,shen2025zoomeye}. However, such redistribution occurs only in screen space, and a second-pass rendering or inference is still required after deciding the RoI, which is expensive for VLMs in the loop.

In this paper, we propose QAPT, a question-aware PT pipeline that tailors the rendering process for the VLM's needs. Unlike existing methods where rendering is a separate process from the VLM task, QAPT reads the questions before rendering and allocates the samples to maximise both the rendering efficiency and the VLM's answer accuracy, by only spending computational resources where it is informative.
QAPT consists of three main components: a \textit{relevance module}, a \textit{budget module}, and a \textit{sample-aware VLM}. For a given question and scene, we first infer the significance of each pixel and path component using the relevance module, with the question and cheap G-Buffers as input. Second, a budget module shoots probe samples to estimate the sampling difficulty and predicts the budget for allocation. Finally, a sample-aware VLM reads our adaptively rendered image, conditioned on the used sampling scheme, to focus on relevant samples only and answer the question with accuracy and efficiency.
To make our relevance module and budget module aware of the VLM's preference, we also design a two-pass training strategy to train some VLM teacher models first and introduce the feedback from them.

By sampling selectively in both path and screen space, our renderings emphasise the question hints and avoid wasting samples on uninformative regions.
By evaluation on a single NVIDIA RTX 4090 GPU, our pipeline can run at $\sim$10 frames per second (fps) with VLM in the loop on these sample-heavy scenes, achieving both higher accuracy and faster speed than offline/real-time path tracing baselines.
In agentic application tests, QAPT brings $\sim$+20/54 p.p. success rates and $\sim$1.6--2.8$\times$ end-to-end speedup.
To summarise, our contributions are:
\begin{itemize}
\item QAPT, a novel pipeline that considers the question before rendering to satisfy the downstream consumer's needs,
\item a path and screen space joint allocation that samples adaptively for rendering efficiency and VLM accuracy, and
\item an integrated pipeline that enables PT in VLM-in-the-loop applications at an interactive frame rate.
\end{itemize}

\begin{figure*}[htb]
\centering
\includegraphics[width = \linewidth]{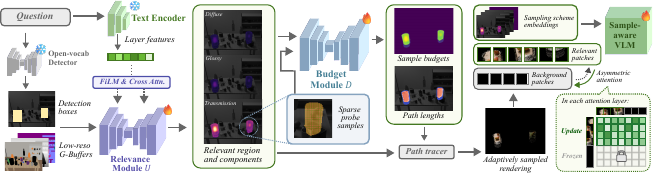}
\caption{
\textbf{The pipeline of QAPT.}
QAPT reads the question before rendering and optimises for the downstream VLM's needs. We first train a relevance module $U$ to predict the relevant region and path components of each input question, then trace sparse probe samples to estimate the sampling difficulty and predict the sampling budget by a budget module $D$. Finally, we fine-tune the VLM to make it aware of the sampling scheme, and read the adaptively sampled images.
To take the VLM's preference into account, we design a two-pass training strategy where VLM teachers are first trained to provide relevance and budget labels, and a final VLM is then fine-tuned based on the outputs of the fine-tuned relevance and budget modules.
}
\label{fig:pipeline}
\end{figure*}

\section{Related work}
\label{sec:related}

\textbf{Adaptive sampling in path tracing.}
Monte-Carlo (MC) renderers~\cite{zwicker2015recent,rousselle2011adaptive,kuznetsov2018deep,hasselgren2020neural} reduce the sampling cost by placing samples where an error estimate is high.
Neural denoisers~\cite{chaitanya2017interactive,bako2017kernel,afra2024intel} can reconstruct from low-spp renderings with G-Buffers, but may introduce over-smoothed appearances.
Path guiding~\cite{vorba2014line,muller2017practical,rath2020variance} learns in which direction a path should continue, and decides how many continuations by Russian roulette and splitting~\cite{vorba2016adjoint,rath2022ears}.
Other ideas like resampled importance sampling~\cite{bitterli2020spatiotemporal,ouyang2021restir}, radiance caching~\cite{muller2021real} and spatio-temporal reconstruction~\cite{schied2017spatiotemporal} are also combined to achieve efficient path tracing in modern renderers.
These methods all aim for a full rendering that fits human perception, while QAPT only focuses on what the VLM needs to answer a specific question.

\textbf{Perceptual, selective and foveated rendering.}
Perceptual error metrics~\cite{bolin1998perceptually,ramasubramanian1999perceptually} and visual attention models~\cite{yee2001spatiotemporal,cater2003detail,sundstedt2004selective} are introduced to decide which regions receive full quality in rendering.
Further, eye trackers are also introduced~\cite{guenter2012foveated,patney2016towards,stengel2016adaptive,meng2018kernel,tursun2019luminance,krajancich2023towards} to achieve foveated rendering, where the surrounding regions are of significantly lower quality and/or resolution~\cite{weier2017perception,wang2023foveated,weier2016foveated,koskela2016foveated,koskela2019foveated,mohanto2024foveated,gao2025saliency}.
However, all of these methods measure the quality by human perception, while we bring such selective rendering to improve the understanding of VLM consumers for a given task.

\textbf{Visual token reduction and VLM foveation.}
Compressing the visual tokens of a VLM helps accelerate the computation.
Training-free methods~\cite{chen2024image,zhang2024sparsevlm,xing2025conical,ye2025fit} drop the tokens that receive little attention inside the language model, or merge and select tokens in or after the vision encoder~\cite{bolya2022token,shang2025llava,yang2025visionzip,arif2025hired,alvar2025divprune,wen2025stop,zhang2025beyond}.
However, such pruning is proven to lose localisation and details~\cite{wen2025token,endo2025feather}.
Another line of work~\cite{khayatkhoei2025mllms,shen2025zoomeye,wang2025divide} combines the foveation imaging systems to focus on the region that a question refers to and reads it again at a higher resolution, or feeds the VLM with the low-quality whole image and high-quality crops at the same time~\cite{chen2025eye,rekimoto2025gazellm,stoiber2026egogazelite}.
Searching policies are also learned for this purpose~\cite{wu2024v,shao2024visual,zheng2026deepeyes,min2026foveated}.
Still, all these methods start from a complete image, reducing mostly the cost of VLM reading but not of rendering.
In contrast, our pipeline renders only where and what the task needs, which also naturally allows us to skip the tokens that hold no samples.

\section{Method}
\label{sec:method}

We propose QAPT, a question-aware path tracing pipeline that allocates samples to the pixels and path components that are most relevant to the question. The full pipeline is illustrated in Fig.~\ref{fig:pipeline}.
We propose a \textit{relevance module} $U$ that predicts the significance of each pixel and path component to the question (Sec.~\ref{sec:u}) and a \textit{budget module} $D$ that predicts the sampling budget and allocates the samples (Sec.~\ref{sec:d}). Finally, we fine-tune a \textit{sample-aware VLM} that ignores regions without useful samples to answer the question (Sec.~\ref{sec:reader}).
To make $U$ and $D$ aware of the VLM's preference, we also design a two-pass training strategy to introduce the feedback from VLM teachers (Sec.~\ref{sec:teacher}).
We also introduce the details of our training and pipeline implementation in our supplementary material.

\subsection{Relevance module}
\label{sec:u}

To allocate samples adaptively according to the question, we first need to know which pixels and which path components (diffuse, specular reflection or transmission) are relevant.
We train a relevance module $U$ that predicts a 3-channel relevance map $\sigma_{b,c}$, where each pixel indicates its significance in the diffuse, glossy and transmission components, respectively.
We provide the network with low-resolution G-Buffers, and the module can be formulated as:
\begin{equation}
    \sigma_{b,c} = U(G, V(Q) \vert E(Q)),
\end{equation}
where $G$ is the albedo, normal and depth G-Buffers at 1/4 resolution, $Q$ is the question text, $V(Q)$ is the output from a frozen open-vocabulary detector (OWLv2~\cite{minderer2023scaling}) that helps locate the objects, and $E(Q)$ is a latent embedding extracted from the downstream VLM layers.
Based on the output of $U$, we define the relevant region $\mathcal{R}$ as:
\begin{equation}
    \mathcal{R} = \{ b \mid \sigma_{b,c} > 0.1 \max (\sigma_{b,c}) \}.
\end{equation}
We also define a relevance score $r_b$ as:
\begin{equation}
    r_b = 1-\prod_c(1-\sigma_{b,c}).
\end{equation}

\paragraph{Sampling components.}
We invest the sampling effort differently for each pixel and path component, by restricting the relevant region and assigning different sampling weights to the components.
For every pixel block $b \in \mathcal{R}$ and component $c\in\{\text{Diffuse},\text{Glossy},\text{Transmission}\}$, $U$ outputs a scalar $\sigma_{b,c}\in(0,1)$. The sampling probability $p_{b,c}$ of each component in tracing later is hereby computed by the normalised $\sigma$:
\begin{equation}
    p_{b,c} = \frac{\sigma_{b,c}}{\Sigma_c \sigma_{b,c}}.
\end{equation}
The relevance map $\sigma_{b,c}$ is only at 1/4 resolution, so that each pixel corresponds to a $4\times4$ block in the final rendering.

\paragraph{Does $U$ know the answer?}
The relevance module is not designed to answer the question, nor is it supervised by the VQA answer directly, but by the evidence and attribution.
$U$ is trained to find possible evidence, and the VLM still needs to reason about the rendered image to answer the question.
For example, by asking \textit{``What is next to the blue glossy mug?''} the relevance module highlights all mugs and their neighbours in the scene with an emphasis on glossy components, but the VLM still needs to read the image to find which is the mentioned one and what is its neighbour.

With a relatively simpler task -- finding the clue instead of using the clue -- the relevance module can be easily trained with a relatively small amount of data, and keep a fast inference speed.
On the other hand, as the positioning of evidence is already done, the VLM can focus on the evidence and reason for the answer with higher accuracy and efficiency, as later described in Sec.~\ref{sec:reader}.

\subsection{Budget module}
\label{sec:d}

After obtaining the relevance map, we already have the regions of evidence to sample. The next question is: How much effort do we need to achieve sufficient sampling for the VLM to answer?
We train a budget module $D$ to answer this question.
The budget module works in the relevant regions, predicting the required sampling effort, and allocating these samples by outputting a budget map in the end.

To measure the sampling difficulty, we first shoot some sparse samples to probe the lighting.
Then the budget module can be represented as:
\begin{equation}
    d_{b,c} = D(G_b, P_{b,c}, r_b),
\end{equation}
where $d_{b,c}$ is the predicted difficulty, and $P_{b,c}$ are the mean and standard deviation of these probe samples for every component.
The difficulty $d_{b,c}$ will be interpreted into two variables that we use to control the sampling process: the number of samples of each pixel, parametrised by an overall budget coefficient $\kappa$, and the path length of each sample, specified by the Russian roulette coefficient.

\paragraph{Number of samples.}
We use a small multilayer perceptron (MLP) $\Phi$ with one hidden layer of 8 units that predicts the overall budget $\kappa$:
\begin{align}
    \kappa &= \Phi ( d_c, p_c, e, N_c ),
    \\
    d_c &= \Sigma_b d_{b,c},
    \\
    p_c &= \Sigma_b p_{b,c},
\end{align}
where $e$ is the exposure and $N_c$ is the number of probes where individual component $c$ is sampled.
After obtaining the overall budget, we distribute $\kappa_b$ samples to each $\mathcal{R}$ block according to its relevance score $r_b$:
\begin{equation}
    \kappa_b = \kappa \frac{r_b}{\Sigma_b r_b}.
\end{equation}
Blocks outside $\mathcal{R}$ receive no samples.

\paragraph{Path length.}
Another important factor that decides the sampling cost is the path length, which is also determined by our budget module.
To keep the sampling unbiased, we manipulate the path lengths by assigning different Russian roulette coefficients.
The survival probability of Russian roulette for each path is defined by:
\begin{equation}
    q_{b,c} = \min (1, d_{b,c}\sqrt{T}),
\end{equation}
where $T$ is the current throughput.
The roulette applies to scattering events starting from the second bounce.

\subsection{Sample-aware VLM}
\label{sec:reader}

With our proposed relevance module and budget module, we can obtain an adaptively sampled rendering.
Our renderings differ from ordinary ones in two ways: most of the frame is black because it holds no samples, and for existing samples, they are also spread unevenly. Therefore, the VLM is designed to adapt to, and also benefit from, such unique inputs.
We implement QAPT on Qwen3-VL-8B~\cite{bai2025qwen3}.
First, our model should have more confidence in well-sampled image regions and components, as they are found to be more relevant; second, it should be able to skip useless patches to accelerate inference.

\textbf{Sampling scheme awareness.}
As the input image can be rendered from arbitrary sampling distributions, we use the sampling scheme to condition the vision transformer (ViT) of our VLM. For every image patch, we stack the component weights $p_{b,c}$ and the number of spp $\kappa_b$, and add them to the patch embedding through a linear layer. Therefore, the VLM knows how densely each region was sampled and which component the samples followed.

\textbf{Acceleration by asymmetric attention.}
The vision encoder processes only the patches that cover the relevant region. In every attention layer, these patches attend to all blank patches as if those showed a black canvas, while the canvas patches do not attend back to the relevant region.
The hidden states of the canvas patches are kept identical to those of an all-black image, which we can pre-compute once and cache.
All patches keep their position encodings in the full frame, so the VLM still knows where in the image the region lies.
In the end, only the visual tokens from the relevant region enter the language model, and the blank patches are all discarded.

\subsection{Two-pass training and VLM teachers}
\label{sec:teacher}

Training $U$ and $D$ requires knowing where the evidence lies and how many samples suffice, and neither is directly observable.
The QA generator only gives a reasonable approximation but can ignore what a VLM actually uses.

To introduce the feedback from VLM consumers, we design a two-pass training strategy, introducing VLM teachers to provide labels for $U$ and $D$.
In the first pass, $U$ and $D$ learn from the generator labels, and VLM teachers are fine-tuned from the raw VLM on renderings of this first-pass pipeline.
Here, we split the training set into two folds and train two individual VLM teachers at the same time on each division.
In the second pass, each teacher reads renderings of unseen scenes from the other fold, and we use them to calibrate the image patches its answer depends on and the smallest sampling budget, only on questions which they answer correctly.
At last, we refine $U$ and $D$ on these labels, and a final VLM consumer for VQA evaluation is fine-tuned on renderings of the second-pass pipeline.
Note that the VLM teachers are not used for final evaluation.

\textbf{Relevance labels.}
The labels of $U$ in the second training pass are only on relevant regions, not components. We keep the component labels from the first pass.
We compute the integrated gradients~\cite{sundararajan2017axiomatic} of the log-probability of the correct option w.r.t. the visual tokens that enter the language model.
The positive attributions, averaged over renderings and normalised to a maximum of one, are used as the relevance labels of $U$ (Sec.~\ref{sec:u}) in the second training pass.

\textbf{Budget labels.}
After the first training pass, we render images from the initial $U$ and $D$ with different sampling budgets, and store all images for the VLM teachers to judge.
For every question, the teacher reads renderings from five different budgets, and the label is the smallest budget whose probability of the correct answer is within 0.05 of the best one.
Questions that the teacher does not answer with a confidence of at least 0.5 at any budget give no label.

\begin{figure}[tb]
\centering
\includegraphics[width = \linewidth]{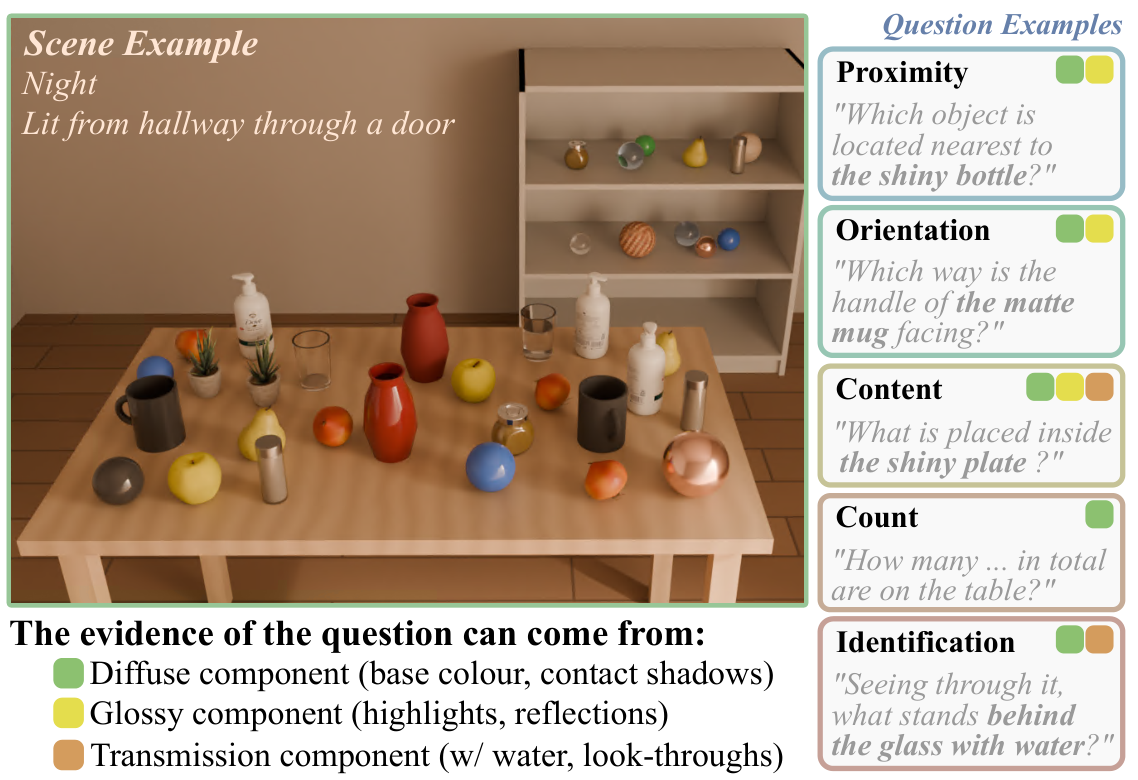}
\caption{We build a controlled dataset where reasoning about hints from accurate appearance and light transport evaluation is critical. The scene is lit by moderate indirect light.
}
\label{fig:dataset}
\end{figure}

\section{Data preparation}
\label{sec:implementation}

We use Blender to build and render our synthetic VQA dataset.
Fig.~\ref{fig:dataset} shows a few examples of the generated scenes and questions.
A procedural generator builds every scene in a $4\times4\times2.7$\,m room, lit by only one or two indirect light sources, such as moonlight through a door or a floor lamp.
We randomly put objects ($\sim$25 per scene) on a table and a shelf. Objects are from scanned real-world objects~\cite{pan2023aria} or procedural shapes with different material parameters, as well as textures from MatSynth~\cite{vecchio2024matsynth}.

Each scene contains several pairs of objects that share the same category and size, but differ only in visible cues, such as the glossiness or a gap floating above the table. Questions are generated referring to the relationship between these objects and other objects, so that the VLM must locate the cues first to decide which object is being asked about, and then answer the specific question.

Five groups of questions are asked: proximity, orientation, counting (with confound from mirror-like objects), content (inside containers) and identification (of objects behind transparent ones).
We make 10 different phrasings of each question type, and use seven of them in the training and validation set, while keeping three of them in the testing set.
The testing set also contains held-out real-world objects.
700 scenes are generated for training, 167 scenes for validation, and 533 scenes for testing. 7 questions are generated per scene, leading to 9,800 QAs in total.
All images are rendered at $960\times720$.

\section{Experiments}
\label{sec:exp}

We first compare our QAPT pipeline with existing baselines on our controlled synthetic VQA dataset (Sec.~\ref{sec:exp-main}). Second, we test QAPT on alternative public datasets (Sec.~\ref{sec:exp-dataset}). We conduct ablation studies on our proposed modules (Sec.~\ref{sec:exp-ablation}), and finally validate the superiority of QAPT in agentic applications (Sec.~\ref{sec:exp-app}).

In our supplementary material, we also include extensive comparison on denoising baselines and global budget adjustments, and verify QAPT on other VLM backbones.

\begin{figure*}[htb]
\centering
\includegraphics[width = \linewidth]{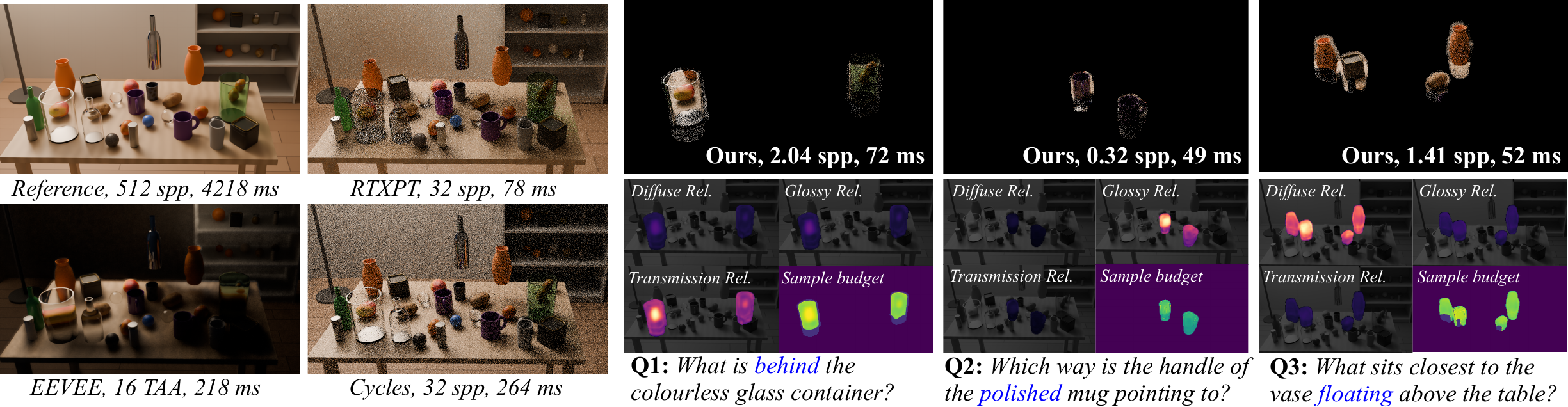}
\caption{
\textbf{Our renderings, relevances and budgets.}
Given the same scene, QAPT renders differently for different input questions, featuring the most relevant regions and components.
In contrast, other rendering baselines spend the samples across the whole image.
}
\label{fig:ud_vis}
\end{figure*}

\begin{figure}[tb]
\centering
\includegraphics[width = \linewidth]{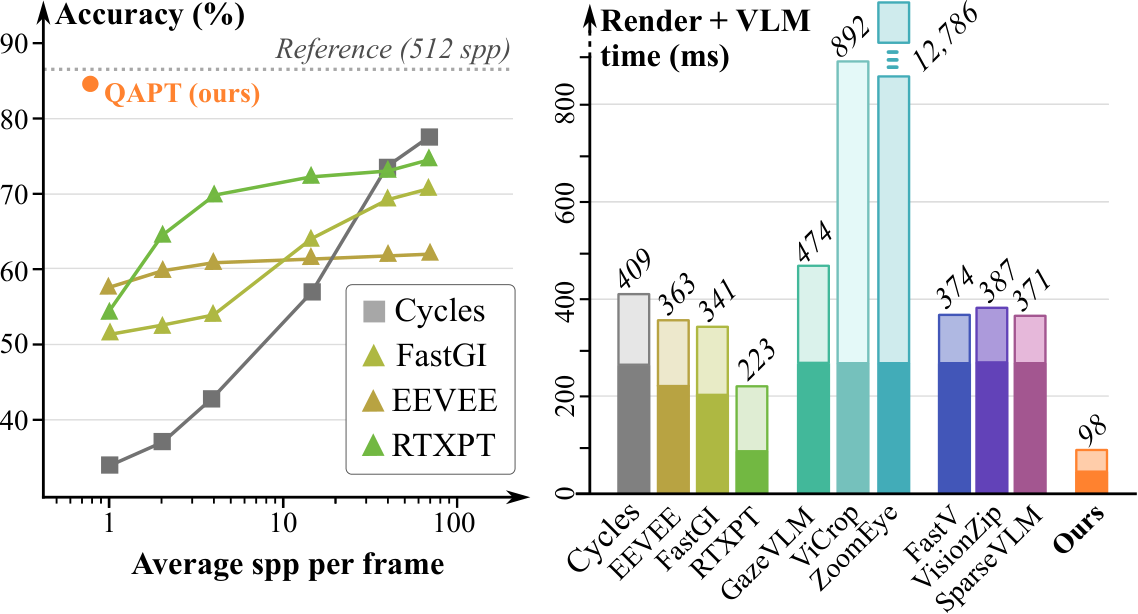}
\caption{
\textit{Left}: Comparing other rendering baselines on VQA accuracy with different numbers of samples.
\textit{Right}: Comparing the end-to-end time cost (render + VLM) with other groups of baseline methods at as-close-as-possible VQA accuracy.
}
\label{fig:main_curve}
\end{figure}

\subsection{Experimental setup}
\label{sec:exp-setup}

\paragraph{Baselines.}
To enjoy the benefit of PT in VLM pipelines under a limited budget, one can either accelerate the rendering or the VLM inference.
In this section, we compare against four groups of methods that can potentially enable PT (or close-fidelity renderings) in VLM loops, including the offline uniform sampling and common rasterisation baselines.
\begin{itemize}
  \item \emph{Uniform PT} with Blender Cycles~\cite{blender2024cycles} in its default settings without denoising; a 512 spp rendering serves as the reference.
  \item \emph{Rendering accelerations} that replace PT with cheaper approximations: rasterisation with screen-space ray tracing (Blender EEVEE Next~\cite{blender2024eevee}), FastGI~\cite{blender2024light}, and real-time PT in RTXPT~\cite{nvidia2026rtx} with ReSTIR~\cite{bitterli2020spatiotemporal,ouyang2021restir}.
  \item \emph{Image-space foveation} that reads a uniformly rendered frame together with high-quality foveas and RoIs: GazeVLM~\cite{chen2025eye}, ViCrop~\cite{khayatkhoei2025mllms} and ZoomEye~\cite{shen2025zoomeye}.
  \item \emph{VLM acceleration} by reducing/compressing the tokens: FastV~\cite{chen2024image}, VisionZip~\cite{yang2025visionzip} and SparseVLM~\cite{zhang2024sparsevlm}.
\end{itemize}
As our method involves VLM fine-tuning, we also fine-tune for each compared method on their renderings to achieve fair comparisons. The language model parts are all intact.

\paragraph{Metrics.}
We evaluate the methods in the following dimensions: VQA accuracy, average spp per frame, number of visual tokens, and the end-to-end time cost per question to achieve a render-answer step.
The timings are measured on an NVIDIA RTX 4090.

\subsection{Comparison with baselines}
\label{sec:exp-main}

\begin{table}[tbp]
\centering
\caption{
\textbf{Comparison on alternative datasets.}
By re-rendering existing VQA datasets under nighttime indirect lighting with the same objects and QAs, our method shows higher accuracy than Uniform PT (32 spp).
The reference is rendered at 512 spp.
}
\label{tab:altdata}
\begin{tabular}{lcccc}
  \toprule
        \textbf{Accuracy (\%)} & \textcolor{tableMuted}{\textbf{Ref.}} & \textbf{Uni. PT} & \cellcolor{tableHighlight}\textcolor{tableAccent}{\textbf{QAPT (ours)}} \\
  \tablemidrule
        CLEVR (night) & \textcolor{tableMuted}{64.6} & 48.1 & \cellcolor{tableHighlight}\textbf{57.9} \\
        Spatial457 (night) & \textcolor{tableMuted}{55.5} & 47.4 & \cellcolor{tableHighlight}\textbf{52.8} \\
  \bottomrule
\end{tabular}
\end{table}

\begin{table}[tbp]
\centering
\caption{
\textbf{Ablation study.}
We remove our proposed components respectively to demonstrate their effectiveness.
$^\dagger$: only feed the relevant patches to the VLM without any background regions. Positional encodings are kept.
}
\label{tab:ablation}
\begin{tabular}{lc}
  \toprule
    \textbf{Ablations} & \textbf{Accuracy (\%)} \\
  \tablemidrule
    \rowcolor{tableHighlight}
    \tableours{Full pipeline} & \textbf{84.0} \\
  \tablemidrule
    w/o asymmetric attention$^\dagger$ & 70.2 \\
    w/o path component relevance & 74.9 \\
    w/o sampling scheme as VLM input & 80.7 \\
    w/o two-pass training & 81.3 \\
    w/o open-vocab detector & 81.6 \\
    w/o budget module & 82.7 \\
  \bottomrule
\end{tabular}
\end{table}

\begin{table}[tbp]
\centering
\caption{
\textbf{Variants comparison.}
We also design two variant baselines for a further comparison, demonstrating the benefits from our sampling, region and token selection.
}
\label{tab:variants}
\begin{tabular}{lc}
  \toprule
    \textbf{Variants} & \textbf{Acc. (\%)} \\
  \rowcolor{tableHighlight}
  \tableours{QAPT (ours)} & \textbf{84.0} \\
    RTXPT (32 spp) + our regions & 78.7 \\
    RTXPT (32 spp) + VisionZip (462 tks.) & 71.2 \\
  \bottomrule
\end{tabular}
\end{table}

\begin{table}[tbp]
\centering
\caption{
\textbf{Comparison in agentic applications.}
We achieve both a higher success rate and end-to-end speed than other rendering baselines.
}
\label{tab:app}
\begin{tabular}{lcccc}
\toprule
\multirow{2}{*}{\textbf{Method}} & \multicolumn{2}{c}{\textbf{Object Moving}}  & \multicolumn{2}{c}{\textbf{Layout Design}} \\
              & \%Success   & Time (s) & \%Success     & Time (s) \\
\tablemidrule
\rowcolor{tableHighlight}
\tableours{QAPT} & \textbf{56} & \textbf{3.35} & \textbf{92} & \textbf{2.21} \\
Cycles   & 20        & 8.20 & 28    & 6.10 \\
EEVEE    & 36        & 9.05 & 38    & 5.58 \\
RTXPT    & 24        & 5.55 & 32    & 4.05 \\
\bottomrule
\end{tabular}
\end{table}

\begin{table*}[tbp]
\centering
\caption{
\textbf{Baseline comparisons.}
We divide the existing methods into four groups and compare the VQA accuracy (chance: 25\%), average spp per frame, number of visual tokens, render and VLM time, and end-to-end time for a render-answer step.
(95\% confidence interval: $\pm$1.2\%.)
$^\dagger$: Assuming the gaze labels are already obtained. In practice, we use GT boxes from the QA generator.
$^\ddagger$: All samples in relevant regions divided by the whole image pixels.
}
\label{tab:main}
\begin{tabular}{lrrrrrc}
\toprule
\multirow{2}{*}{\textbf{Method}} & \multirow{2}{*}{\begin{tabular}[r]{@{}r@{}}\textbf{Average spp}\\
\textbf{per frame}\end{tabular}} & \multirow{2}{*}{\begin{tabular}[r]{@{}r@{}}\textbf{Render} \\
\textbf{time (ms)}\end{tabular}} & \multirow{2}{*}{\textbf{\#Tokens}} & \multirow{2}{*}{\begin{tabular}[r]{@{}r@{}}\textbf{VLM} \\
\textbf{time (ms)}\end{tabular}} & \multirow{2}{*}{\begin{tabular}[r]{@{}r@{}}\textbf{End-to-end} \\
\textbf{time (ms)}\end{tabular}} & \multirow{2}{*}{\begin{tabular}[r]{@{}r@{}}\textbf{VQA accuracy}\\
\textbf{(\%)}\end{tabular}} \\
 & & & & & & \\
\tablemidrule
Blender Cycles~\cite{blender2024cycles}    & 1 & 35 & 660 & 145 & 180 & 34.4 \\
                                            & 4 & 61 & 660 & 145 & 206 & 42.8 \\
                                            & 32 & 264 & 660 & 145 & 409 & 73.0 \\
\tablemidrule
Blender EEVEE Next~\cite{blender2024eevee}  & 1 TAA & 180 & 660 & 145 & 325 & 57.4 \\
                                            & 16 TAA & 218 & 660 & 145 & 363 & 60.9 \\
FastGI~\cite{blender2024light}              & 1 & 30 & 660 & 145 & 175 & 51.3 \\
                                            & 4 & 50 & 660 & 145 & 195 & 51.8 \\
                                            & 32 & 196 & 660 & 145 & 341 & 70.3 \\
RTXPT~\cite{nvidia2026rtx}                  & 1 & \textbf{2} & 660 & 145 & 147 & 54.3 \\
                                            & 4 & 10 & 660 & 145 & 155 & 69.9 \\
                                            & 32 & 78 & 660 & 145 & 223 & 72.9 \\
\tablemidrule
GazeVLM~\cite{chen2025eye}$^\dagger$               & 32 & 264 & 2,494 & 210 & 474 & 75.2 \\
ViCrop~\cite{khayatkhoei2025mllms}, 3 VLM calls       & 32 & 264 & 2,656 & 628 & 892 & 71.0 \\
ZoomEye~\cite{shen2025zoomeye}, 50 VLM calls    & 32 & 264 & 62,859 & 12,522 & 12,786 & 73.8 \\
\tablemidrule
FastV~\cite{chen2024image}          & 32 & 264 & 348 & 110 & 374 & 64.3 \\
VisionZip~\cite{yang2025visionzip}  & 32 & 264 & 64 & 83 & 347 & 59.0 \\
                                    & 32 & 264 & 192 & 104 & 368 & 68.1 \\
                                    & 32 & 264 & 462 & 123 & 387 & 69.8 \\
SparseVLM~\cite{zhang2024sparsevlm} & 32 & 264 & 64 & 98 & 362 & 58.2 \\
                                    & 32 & 264 & 124 & 105 & 369 & 63.3 \\
                                    & 32 & 264 & 188 & 107 & 371 & 66.6 \\
\tablemidrule
\rowcolor{tableHighlight}
\tableours{QAPT (Ours)}  & \textbf{0.8}$^\ddagger$ & 54 & \textbf{45} & \textbf{44} & \textbf{98} & \textbf{84.0} \\
\tablemidrule
\tableref{Reference}                       & \tableref{512} & \tableref{4,017} & \tableref{660} & \tableref{145} & \tableref{4,162} & \tableref{86.4} \\
\bottomrule
\end{tabular}
\end{table*}

In Table~\ref{tab:main}, we compare with all baseline methods on our testing VQA dataset. Most methods struggle with the trade-off between speed and accuracy, while our QAPT only focuses on the evidence areas for the VLM, therefore achieving the overall highest accuracy and an interactive frame rate with only $\sim$0.8 spp cost on average.

In Fig.~\ref{fig:ud_vis}, we visualise the outputs from other rendering baselines and QAPT. QAPT can intelligently decide the rendering regions and components from the question, and decide a different sampling budget for different cases.

Compared to rendering acceleration methods, instead of balancing between rendering speed and visual fidelity, we optimise for VLM understanding by offering spatially incomplete renderings with emphasised evidence, achieving both efficiency and VQA accuracy.
As our sampling is still unbiased, these samples can be reused in future rendering if further questions are asked for the same view.

Unlike image-space foveation methods, we do not feed the crops individually into the model as separate images, but keep the spatial relationship between patches as in the original image, leading to better VLM understanding and higher VQA accuracy.
Additionally, these methods usually require multiple rendering/inference passes or auxiliary devices or labels to indicate the gaze, which is more expensive.

Compared to VLM token compression and acceleration methods, we completely drop tokens outside the relevant regions and introduce asymmetric attention, leading to much lower inference cost.
Also, our question texts are already embedded during the rendering stage, which also saves time for VLM inference, compared to other methods.

\subsection{Alternative datasets}
\label{sec:exp-dataset}

We also re-implement and evaluate our pipeline on different public VQA datasets (CLEVR~\cite{johnson2017clevr} and Spatial457~\cite{wang2025spatial457}).
As rendering under standard laboratory lighting is less challenging and usually does not require PT, we re-render these datasets to simulate daily scenes with more demanding lighting conditions. We render them under indirect lighting at nighttime, keeping all the object layouts and QAs untouched.

In Table~\ref{tab:altdata}, we compare the VQA accuracy of QAPT and uniform PT on re-rendered VQA datasets, and our method still achieves higher accuracy.
Since these datasets are not designed for evaluating VLMs under intense rendering conditions, they do not typically include complex materials or questions referring to appearance-dependent cues, which can limit the advantages of our method.

\begin{figure*}[htb]
\centering
\includegraphics[width = \linewidth]{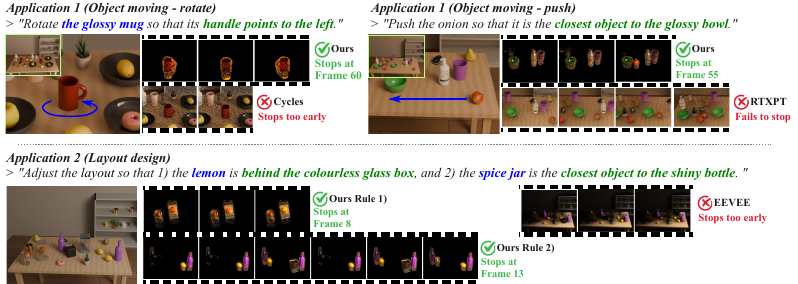}
\caption{
We test QAPT in two agentic applications, where the VLM serves as a critic for object movement and layout updates.
Compared to other rendering baselines, our pipeline achieves a higher success rate in shorter end-to-end time.
See Table~\ref{tab:app} for quantitative results.
}
\label{fig:app}
\end{figure*}

\subsection{Ablation study}
\label{sec:exp-ablation}

In Table~\ref{tab:ablation}, we demonstrate the effects of our proposed modules by removing them individually.
Without our asymmetric attention, a brute-force token removal causes a significant performance drop, as the VLM fails to understand the object distribution precisely.
Removing the component relevance and using the default sampling weights instead also obviously damages the accuracy.
Without awareness of the sampling scheme, it is difficult for the VLM to understand the noisy renderings.
Two-pass training helps focus on regions that the VLM really uses, and the open-vocabulary detector improves the generalisation of the relevance module on unseen objects.
Removing the budget module leads to minimal performance drop, but it would need $\sim$4$\times$ extra samples per frame to achieve the same VQA accuracy.
Completely removing the relevance module will degrade our method to uniform PT; therefore, we do not include it in this table.

In Table~\ref{tab:variants}, we also use two variant baselines to further analyse the benefits of our designs.
Our improvement comes from three aspects: sampling, region selection and token reduction. The question-aware insight presents a relevance module that provides region selection, which enables minimum sampling, and naturally leads to a reduction in tokens while keeping the performance.
Such improvement cannot be achieved by simply combining existing approaches.

\subsection{Application}
\label{sec:exp-app}

We demonstrate the efficiency and effectiveness of QAPT in two agentic application scenarios, where the VLM is used in the loop as a critic.
We tested 50 different scenes with moderate indirect light sources for each task.
Whether the task succeeds is decided by pre-defined scene conditions, and we deploy the VLMs as critics and evaluate the effect of different rendering pipelines.
VLMs make no decisions for the agent's moves in the applications.
We report the average time cost (only for successful scenes) and success rate of each task in Table~\ref{tab:app}, and visualise examples in Fig.~\ref{fig:app}.
We use 32 spp for both Blender Cycles~\cite{blender2024cycles} and RTXPT~\cite{nvidia2026rtx}, and 16 TAA for rasterisation (Blender EEVEE Next~\cite{blender2024eevee}).

\textit{Application 1 (Object moving).}
The agent is required to push, pull or rotate a specific object in the scene until its placement meets a preset standard.
For example, \textit{``Turn the shiny mug so that its handle points to the left.''}
The VLM serves as the critic by answering \textit{``Which direction is the handle of the shiny mug pointing?''}
The rollout of each scene spans no more than 100 frames (i.e., render-answer steps) before it is counted as a failure.

\textit{Application 2 (Layout design).}
The agent keeps changing the layout of the scene by swapping object locations, using a pre-defined heuristic search routine, until two preset standards are satisfied at the same time.
For example, \textit{``Rearrange the layout so that A is in B, and C is closest to D.''}
The VLM serves as the critic by answering \textit{``What is inside B?''} and \textit{``Which object is closest to D?''} at the same time.
The searching procedure of each scene is designed to succeed within 20 frames before being judged as a failure.

\section{Conclusion}
\label{sec:conclusion}

We presented QAPT, a novel path tracing pipeline that tailors the rendering process to optimise VLM perception, instead of satisfying human eyes.
A relevance module is proposed to predict the evidence regions and path components to sample, as well as a budget module to predict and allocate the sampling budgets.
Such re-allocation in both path and screen space enables cheaper rendering and faster VLM inference, and achieves higher VQA accuracy.
Finally, we enable PT with VLM in the loop at $\sim$10 fps on an NVIDIA RTX 4090 GPU, and outperform other rendering baselines with a higher success rate and shorter end-to-end time on two agentic applications.

\textit{Limitations.}
QAPT produces one rendering for each specific question, which is less efficient when many questions are asked only for one view at the same time.
In QAPT, pixels outside the relevant regions are not sampled at all, which might lead to wrong answers if the relevance module completely fails to cover the targets.
QAPT requires an editable open-source VLM as a backbone, as we design to fine-tune the VLM to read our adaptively sampled images.

\textit{Future work.}
An interesting future direction is to integrate the confidence and feedback from VLM inference, and to re-sample the relevant regions on the fly.
Furthermore, leveraging agents to decide relevant regions from cheap G-Buffers is also a promising direction.

\section*{Acknowledgement}
This work was supported by the ERC Consolidator Grant Gen3D (101171131) of Matthias Nießner. We thank Angela Dai for the video voice-over.

\section*{LLM usage statement}
LLMs~\cite{opus55,astra6} assisted with code writing and debugging during the research stage, and with polishing grammar and proofreading the manuscript. In our data pipeline, Claude Opus 5.5~\cite{opus55} generated different phrasings and labelled the relevant path component (diffuse/glossy/transmission) of each generated question in the first training pass. All experimental results and edited texts were inspected and verified by the authors to ensure accuracy and originality. No image-generation AI tools were used.

{
    \small
    \bibliographystyle{ieeenat_fullname}
    \bibliography{main}
}

\clearpage
\maketitlesupplementary
\appendix

In this supplementary material, we describe our training details and pipeline implementation (Sec.~\ref{sec:training}).
Furthermore, we conduct an extensive comparison with denoising baselines (Sec.~\ref{sec:denoise}) and
 discuss the effect of the global sampling budget of our method (Sec.~\ref{sec:budget}).
Finally, we implement and test QAPT on alternative VLM backbones (Sec.~\ref{sec:models}).

\section{Training details and integration}
\label{sec:training}

\paragraph{Relevance module.}
In the first training pass, we supervise $U$ with the ground-truth region of all possibly mentioned objects in the question, and the components are labelled by a large language model (LLM)~\cite{opus55} during QA generation. The labelled region is dilated by 8 pixels and attached with a 40-pixel band below the object to include the contact shadows.
We train $U$ with a combined loss function expressed as:
\begin{align}
    \mathcal{L}_{U} &= \mathcal{L}_\mathrm{BCE} + \lambda_1 \mathcal{L}_\mathrm{Dice} + \lambda_2 \mathcal{L}_\mathrm{CE}, \\
    \mathcal{L}_\mathrm{BCE} &= \frac{1}{3|\mathcal{R}|} \sum_{b \in \mathcal{R},c} [ -y_{b,c} \log \sigma_{b,c} - (1 - y_{b,c}) \log (1 - \sigma_{b,c}) ], \\
    \mathcal{L}_\mathrm{Dice} &= 1 - \frac{2 \Sigma_b r_b y_b + 1 }{\Sigma_b r_b + \Sigma_b y_b + 1}, \\
    \mathcal{L}_\mathrm{CE} &= \frac{1}{|\mathcal{R}|} \sum_{b \in \mathcal{R}} [-\sum_c \frac{y_{b,c}}{\sum_c y_{b,c}} \log \mathrm{softmax} (\sigma^\prime_{b,c})],
\end{align}
where $y_{b,c}$ is the label, $y_b=\sum_c y_{b,c}$, and $\sigma^\prime_{b,c}$ is $\sigma_{b,c}$ before sigmoid.
$\mathcal{L}_\mathrm{BCE}$ and $\mathcal{L}_\mathrm{Dice}$ help with component and region selection, respectively, while $\mathcal{L}_\mathrm{CE}$ encourages the model to avoid averaged results in component selection.
In practice, we set both $\lambda_1$ and $\lambda_2$ to 0.5.
In the second pass, we keep the same loss function but only replace the labels.

\paragraph{Budget module.}
In the first training pass, we train the $D$ network with noise statistics measured from 32 independent renderings of the training scenes, and it is supervised with the Gaussian negative log-likelihood of the variance:
\begin{equation}
    \mathcal{L}_{D} = \sum_c \sum_{b \in \mathcal{R}} [\frac{z^2_{b,c}}{d^2_{b,c}} + \mathrm{log} d^2_{b,c}],
\end{equation}
where $z^2_{b,c}$ is the measured noise label.
In the second pass, we train the budget MLP from the VLM teachers' feedback using $\mathcal{L}_2$ loss with L-2 regularisation ($\lambda=0.01$).

\paragraph{Implementation details.}
The relevance module $U$ and budget module $D$ are both small U-Nets, trained for 30 epochs in the first pass (AdamW, learning rate $1.5\times10^{-3}$) and fine-tuned for 10 epochs on the teacher labels (learning rate $5\times10^{-4}$).
$U$ is a conditional U-Net with cross-attention whose blocks are modulated by FiLM~\cite{perez2018film}.
The sample-aware VLM and VLM teachers are developed upon Qwen3-VL-8B~\cite{bai2025qwen3}, fine-tuned by rank-16 LoRA~\cite{hu2021lora}.
The fine-tuning takes $\sim$4 hours on 2 NVIDIA RTX A6000 GPUs.
We implement QAPT in Blender 4.2 with a modified Cycles CUDA kernel. The modules run on the GPU inside Blender with PyTorch.
During inference, the open-vocabulary detector takes 4.4 ms, and the relevance module takes 5 ms. Probe sampling takes 8.8 ms, and budget module takes 3 ms.
The embedding of question is included in the render time, which happens before our relevance module.
We use Blender to generate G-Buffers during the rendering stage, which can be potentially further accelerated by, e.g., precomputation.

\section{Comparison with denoising}
\label{sec:denoise}

QAPT is orthogonal to denoising methods, and both existing rendering baselines and our method can benefit from denoising.
In Table~\ref{tab:denoise}, we report the quantitative results for denoising baselines by either enabling the native denoiser in their pipeline (if applicable), or processing the generated images with an open-source denoiser~\cite{afra2024intel}.

When applying a denoiser, our method only needs to process the relevant region, which is more efficient in computation. In contrast, other methods still need to invest the sampling cost to reach a decent image fidelity.

\begin{table*}[h]
\centering
\caption{
\textbf{Comparison with denoising baselines.}
Apart from RTXPT~\cite{nvidia2026rtx}, we also process images from other rendering baselines from our main paper with an open-source denoiser~\cite{afra2024intel} and compare their final VQA accuracies.
}
\label{tab:denoise}
\begin{tabular}{lrrrrrc}
\toprule
\multirow{2}{*}{\textbf{Method}} & \multirow{2}{*}{\begin{tabular}[r]{@{}r@{}}\textbf{Average spp}\\
\textbf{per frame}\end{tabular}} & \multirow{2}{*}{\begin{tabular}[r]{@{}r@{}}\textbf{Render} \\
\textbf{time (ms)}\end{tabular}} & \multirow{2}{*}{\textbf{\#Tokens}} & \multirow{2}{*}{\begin{tabular}[r]{@{}r@{}}\textbf{VLM} \\
\textbf{time (ms)}\end{tabular}} & \multirow{2}{*}{\begin{tabular}[r]{@{}r@{}}\textbf{End-to-end} \\
\textbf{time (ms)}\end{tabular}} & \multirow{2}{*}{\begin{tabular}[r]{@{}r@{}}\textbf{VQA accuracy}\\
\textbf{(\%)}\end{tabular}} \\
 & & & & & & \\
\tablemidrule
Blender Cycles~\cite{blender2024cycles} + OIDN~\cite{afra2024intel}      & 1 & 40 & 660 & 145 & 185 & 53.1 \\
                                                         & 4 & 68 & 660 & 145 & 213 & 61.2 \\
                                                         & 32 & 271 & 660 & 145 & 416 & 74.5 \\
\tablemidrule
FastGI~\cite{blender2024light} + OIDN~\cite{afra2024intel}               & 1 & 35 & 660 & 145 & 180 & 53.9 \\
                                                       & 4 & 57 & 660 & 145 & 202 & 55.4 \\
                                                       & 32 & 202 & 660 & 145 & 347 & 75.7 \\
RTXPT~\cite{nvidia2026rtx} + denoiser (native)                   & 1 & 8 & 660 & 145 & 153 & 65.0 \\
                                                         & 4 & 16 & 660 & 145 & 161 & 70.3 \\
                                                         & 32 & 85 & 660 & 145 & 230 & 75.4 \\
\tablemidrule
\rowcolor{tableHighlight}
\tableours{QAPT (Ours)}  & \textbf{0.8} & 54 & \textbf{45} & \textbf{44} & \textbf{98} & \textbf{84.0} \\
\tablemidrule
\tableref{Reference}                       & \tableref{512} & \tableref{4,017} & \tableref{660} & \tableref{145} & \tableref{4,162} & \tableref{86.4} \\
\bottomrule
\end{tabular}
\end{table*}

\section{Global budget multiplier}
\label{sec:budget}

\begin{figure*}[htb]
\centering
\includegraphics[width = \linewidth]{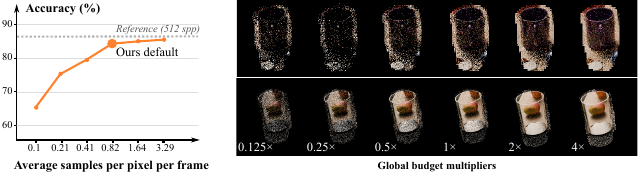}
\caption{
The relationship between a global sampling budget multiplier and the final accuracy. By applying a global budget multiplier, we can invest more in sampling and achieve higher accuracy.
With more samples invested, the cues (such as highlights) are more distinguishable from the sampling noise.
We use the $1\times$ configuration in practice.
}
\label{fig:budget}
\end{figure*}

QAPT achieves advanced VQA accuracy with only $\sim$0.8 spp on average, and the budget is predicted from our proposed budget module. However, it is still possible to spend more effort in sampling by applying a global multiplier for all pixels while keeping the distribution within regions.
In Fig.~\ref{fig:budget}, we show the relationship between the global budget scaling and the final VQA accuracy, as well as the visualisation of the rendered images.
With more sampling budgets, the visual cues (like highlights) are more distinguishable from the sampling noise.
In practice, we keep the $1\times$ budget as our recommended setting, as it achieves a good balance between sampling cost and accuracy.

\section{Alternative VLMs}
\label{sec:models}

QAPT is not restricted to any specific downstream VLM consumers. In Table~\ref{tab:altbase}, we re-implement our pipeline with alternative VLMs (InternVL3.5-8B~\cite{wang2025internvl3} and LLaVA-OneVision-7B~\cite{li2024llava}) as the backbone, with the same training data and recipe.
QAPT achieves close VQA performance across VLMs of similar parameter counts, and significantly outperforms uniform sampling consistently.

\begin{table}[h]
\centering
\caption{
\textbf{QAPT on alternative VLMs.}
We test our pipeline with different VLMs as the backbone, and compare the VQA accuracy vs. uniform PT at equal render time.
}
\label{tab:altbase}
\begin{tabular}{lccc}
  \toprule
        \textbf{Acc. (\%)} & \textbf{Qwen3-VL} & \textbf{InternVL3.5} & \textbf{LLaVA} \\
  \tablemidrule
        Uni. PT & 42.8 & 41.9 & 46.3  \\
        \rowcolor{tableHighlight}
        \tableours{QAPT (ours)} & \textbf{84.0} & \textbf{76.0} & \textbf{85.4} \\
  \bottomrule
\end{tabular}
\end{table}

\end{document}